%% file: main.tex
\documentclass[letterpaper]{article} 
\usepackage[preprint]{aaai2027}  
\usepackage[hyphens]{url}  
\usepackage{graphicx} 
\usepackage{natbib}  
\usepackage{caption} 
\usepackage{algorithm}
\usepackage{algorithmic}

\usepackage{newfloat}
\usepackage{listings}
\DeclareCaptionStyle{ruled}{labelfont=normalfont,labelsep=colon,strut=off} 
\floatstyle{ruled}
\newfloat{listing}{tb}{lst}{}
\floatname{listing}{Listing}

\usepackage{booktabs}

\title{AnchorFlowNet: Extreme Point Cloud Upsampling via Point-Anchored Completion and Distribution-Aware Flow Matching}

\author{
    Guowei Fu\textsuperscript{\rm 1},
    Wenhao Rao\textsuperscript{\rm 1},
    Zhengyezi Wang\textsuperscript{\rm 1},
    Dening Lu\textsuperscript{\rm 2},
    Honghua Chen\textsuperscript{\rm 3},
    Qian Xie\textsuperscript{\rm 1}\corresponding
}
\affiliations{
    \textsuperscript{\rm 1}University of Leeds, Leeds, UK\\
    \textsuperscript{\rm 2}University of Calgary, Calgary, AB, Canada\\
    \textsuperscript{\rm 3}Lingnan University, Hong Kong, China\\
    dwdh0363@leeds.ac.uk, gsvh0642@leeds.ac.uk, zsfn0878@leeds.ac.uk\\
    dening.lu@ucalgary.ca, honghuachen@ln.edu.hk, Q.Xie2@leeds.ac.uk
}

\usepackage{multirow}
\usepackage{xcolor}
\usepackage{placeins}
\usepackage{amsmath}
\usepackage{amssymb}

\begin{document}

\maketitle

\begin{abstract}
Most point cloud upsampling methods assume that sparse inputs retain reliable local neighborhoods. This assumption fails under long-range sensing, low-resolution scanning, and severe occlusion, where observations are scarce and locally corrupted. We study Extreme Point Cloud Upsampling (EPU), which aims to recover dense geometry from unreliable sparse anchors. We propose AnchorFlowNet, a two-stage framework that first reconstructs anchor-centered local support and then refines the resulting point distribution via flow matching. The completion stage encodes local patches, models cross-patch context with a masked Transformer, and predicts support slots for neighboring regions. The refinement stage learns a time-conditioned velocity field from Sinkhorn-aligned transport pairs, with costs combining geometric distance and distribution-gradient consistency. Rather than merely reducing shape-level error, this stage acts as a distribution-level corrector, improving point regularity around thin structures and sharp edges, where extreme upsampling often produces uneven or wiggly layouts. We further introduce GeoHard, a difficulty-aware sparse-input protocol that selectively degrades geometry-sensitive regions while preserving recoverable anchors. Experiments on synthetic sparse inputs and real scans demonstrate improved geometric fidelity, distribution quality, and robustness to structure-sensitive degradation.
\end{abstract}

\begin{links}
    \AddToHookNext{cmd/url/before}{\par\nobreak\noindent}
    \link{Code}{https://github.com/CodeMonkey19940630/AnchorFlowNet}
\end{links}

\section{Introduction}
\label{sections:introduction}

Point clouds are widely used to represent 3D geometry in autonomous driving, robotic perception, virtual reality, and 3D reconstruction \cite{guo2020deep,bello2020deep}. However, real-world point clouds are often incomplete and irregularly sampled \cite{li2019pu}. Point cloud upsampling recovers densely and uniformly sampled point sets from sparse observations, benefiting downstream perception and modeling tasks \cite{zhang2022point}.

Recent learning-based methods largely follow an interpolation-driven paradigm, either by expanding latent features and regressing point coordinates \cite{yu2018pu,qian2021pu} or by generating seed points with predicted spatial offsets \cite{qian2020pugeo,li2021point,du2022point}. Although effective under conventional settings, these methods typically assume moderate upsampling ratios and sparse inputs that retain reliable local neighborhoods~\cite{zhang2022point,he2023grad}. Consequently, they mainly densify geometric support already present in the input.

\begin{figure}[t]
  \centering
  \includegraphics[width=\linewidth]{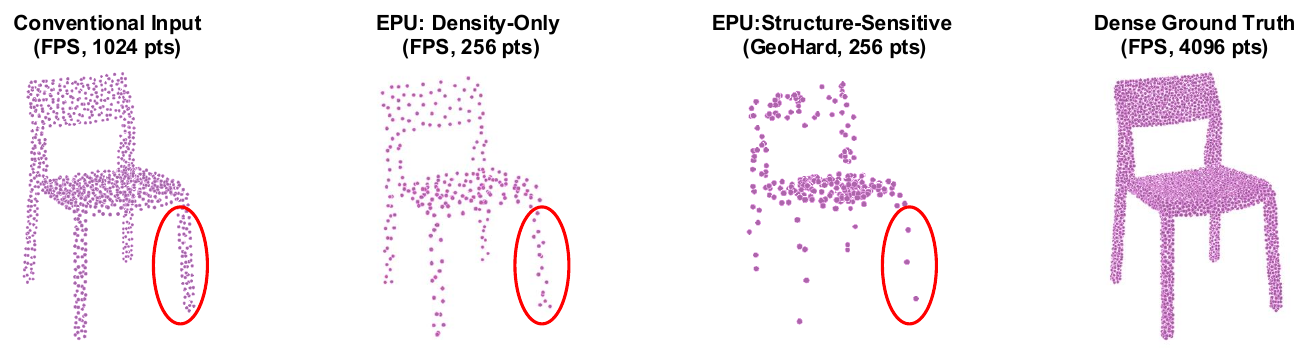}
\caption{Conventional 1,024-point farthest point sampling (FPS) and 256-point EPU inputs share a 4,096-point target. Within EPU, GeoHard weakens geometry-sensitive support relative to FPS (red ellipses) while retaining recovery anchors.}
\label{figure:different_input}
\end{figure}

In practice, long-range sensing, low-resolution scanning, and severe occlusion can violate this assumption, producing extremely sparse observations with structure-sensitive local degradation~\cite{berger2017survey,you2022up,yu2021pointr}. To characterize this regime, we study Extreme Point Cloud Upsampling (EPU), where sparsity involves both low point density and uneven support loss around geometry-sensitive regions. As shown in Figure~\ref{figure:different_input}, inputs with the same number of points may differ substantially in the recoverable geometric evidence. Toward thin structures, sharp edges, and rapidly varying surfaces, such loss of support creates incomplete or misleading neighborhoods, shifting upsampling from density enhancement to local structure recovery from scarce observations~\cite{yuan2018pcn}. Under these conditions, interpolation can amplify local errors, causing missing details, topological distortions, outliers, and uneven distributions~\cite{he2023grad,li2021point}.

To address EPU, we propose AnchorFlowNet, a two-stage framework for point-anchored local support completion and distribution-aware flow matching refinement. Where sparse neighborhoods make interpolation unreliable, the completion stage draws on learned shape priors to infer missing surface samples, while observed anchors impose spatial constraints on these prior-driven predictions, thereby reducing ambiguity in the inferred local geometry. Each observed point anchors a patch token encoding relative geometry and local scale. During training, we randomly mask patch tokens while retaining their positional embeddings. A patch-token Transformer models cross-anchor dependencies, while support-slot queries attend to neighboring context tokens to predict an initial dense point set through support-slot offsets and residual deformation.

The completed set is further refined via flow matching~\cite{lipman2023flow}. During training, perturbed completed points are aligned with the dense ground truth through distribution-aware Sinkhorn alignment~\cite{cuturi2013sinkhorn}, whose cost combines geometric proximity with directional consistency relative to the negative gradient of the distribution discrepancy. The aligned pairs define linear transport paths for learning a time-conditioned point-wise velocity field under the flow matching objective. At inference, Euler integration acts as a conservative distribution-level corrector, improving point uniformity and structural regularity around thin structures while preserving the recovered geometry.

Beyond architecture, EPU requires sparse inputs that capture structure-sensitive degradation rather than uniform point-count sparsity alone. We therefore introduce GeoHard, a difficulty-aware sparse construction protocol for training and evaluation. As shown in Figure~\ref{figure:different_input}, GeoHard weakens local evidence around geometry-sensitive regions while preserving sufficient anchors for recoverability, producing hard yet recoverable inputs that encourage robust point-anchored support completion. Our contributions are summarized as follows:

\begin{itemize}
\item We formulate Extreme Point Cloud Upsampling (EPU), where low density and structure-sensitive support loss require local recovery beyond interpolation.

\item We propose AnchorFlowNet, which recovers anchor-centered supports via masked patch-token Transformer context modeling and cross-patch support-slot prediction.

\item We develop a distribution-aware flow matching refiner that couples Sinkhorn alignment with a time-conditioned velocity field to improve point regularity while preserving surface geometry.

\item We introduce GeoHard, a difficulty-aware sparse-input protocol that weakens geometry-sensitive regions while retaining recoverable anchors. Controlled ShapeNet tests validate GeoHard. No-reference metrics assess AnchorFlowNet’s zero-shot performance on real scans.
\end{itemize}

\section{Related Work}
\label{sections:related_work}
\paragraph{Learning-Based Point Cloud Upsampling.}
Early upsampling methods rely on optimization or handcrafted resampling, such as edge-aware and CVT-based strategies~\cite{huang2013edge,chen2018point}. While improving density and regularity, they typically assume local smoothness and thus struggle with sharp structures, complex geometry, and non-uniform sampling.

Learning-based methods acquire geometric priors by expanding latent features into dense coordinates~\cite{yu2018pu,yifan2019patch,li2019pu,qiu2022pu,liu2022spu} or by directly generating, displacing, and projecting points in geometric space~\cite{mao2022pu,zhao2022self,li2024learning}. Under extreme upsampling, however, unreliable neighborhoods and incomplete local support destabilize feature expansion and make point-space refinement susceptible to artifacts, topology distortion, error accumulation, and uneven distributions. We therefore formulate EPU as anchor-constrained local support recovery beyond interpolation, treating sparse observations as incomplete yet informative geometric evidence.

\paragraph{Point Cloud Completion and Masked Modeling.}
Point cloud completion restores missing geometry from partial observations~\cite{yuan2018pcn,xie2020grnet}, typically using global shape priors through encoder--decoder, coarse-to-fine, surface-generation, graph-based, or Transformer architectures~\cite{xiang2021snowflakenet,yu2021pointr}. While effective for globally plausible recovery, these methods target partial scans rather than EPU, which demands faithful and uniformly sampled local surfaces.

Masked point modeling learns geometric priors by reconstructing masked or corrupted points or patches from visible context~\cite{yu2022point,pang2023masked,liu2022masked}. Despite its relevance, it is typically used as a self-supervised feature- or patch-level pretext task, leaving dense coordinate generation, local surface consistency, and distribution regularity insufficiently addressed. In AnchorFlowNet, masking instead regularizes cross-anchor context: observed points remain anchors, while degraded local supports are recovered through contextual reasoning and residual prediction.

\paragraph{Flow Matching for Point Cloud.}
Flow matching learns continuous velocity fields that transport samples between distributions~\cite{lipman2023flow}, offering an efficient ODE-based alternative to diffusion~\cite{ho2020denoisingdiffusionprobabilisticmodels}. Recent 3D transport models apply this principle to the generation of point-clouds from noise~\cite{wu2022fastpointcloudgeneration} and to upsampling, where PUFM starts from points obtained by midpoint interpolation~\cite{liu2026pufm}.
In EPU, however, incomplete or misleading neighborhoods can make midpoint interpolation unreliable near thin structures. Transport from these interpolated points is difficult because the model must jointly recover geometry and regularize the point distribution from ambiguous observations. We therefore apply transport only after explicit local support recovery, using it to refine the resulting dense point distribution.

\begin{figure}[t]
  \centering
   \includegraphics[width=\linewidth]{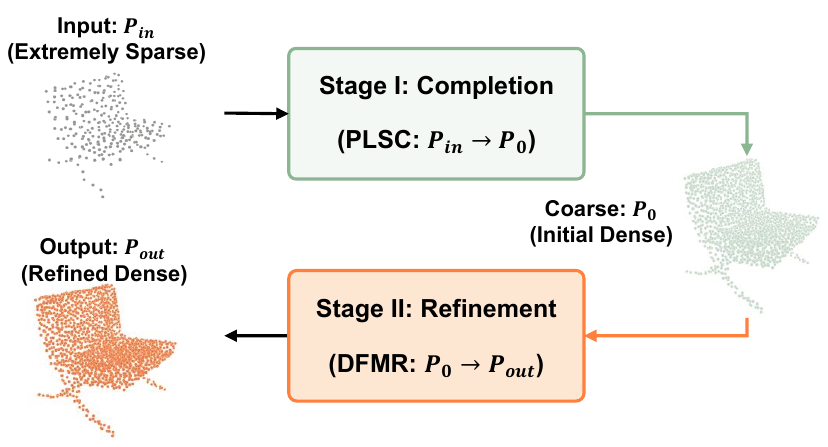}
   \caption{Overall AnchorFlowNet pipeline. The extremely sparse input $P_{\mathrm{in}}$ is first completed into an initial dense point cloud $P_0$ by point-anchored local support completion (PLSC) and then refined into $P_{\mathrm{out}}$ by Distribution-aware Flow Matching Refinement (DFMR). We train PLSC with ground-truth supervision, then freeze it before training DFMR.}
\label{figure:pipeline}
\end{figure}

\section{Method}
\label{sections:method}
We address Extreme Point Cloud Upsampling (EPU) with AnchorFlowNet, which couples point-anchored local support completion with distribution-aware refinement. Given an extremely sparse input \(P_{\mathrm{in}}=\{p_i\}_{i=1}^{N_s}\subset\mathbb{R}^3\), we predict a dense point cloud
\(P_{\mathrm{out}}\in\mathbb{R}^{N\times3}\), where \(N=rN_s\) and \(r\) is the upsampling ratio. Unlike conventional upsampling~\cite{yu2018pu,li2019pu,qian2021pu,li2021point}, EPU considers inputs with severely degraded local support, shifting the task from interpolation-driven densification to faithful local geometry recovery.

Following completion-then-refinement designs~\cite{yuan2018pcn,yu2021pointr}, AnchorFlowNet comprises two stages, as shown in Figure~\ref{figure:pipeline}:

\begin{equation}
P_0=\mathcal{C}_{\theta}(P_{\mathrm{in}},r),
\quad
P_{\mathrm{out}}=\mathcal{R}_{\phi}(P_0).
\label{eq:overall_pipeline}
\end{equation}
Here, the completion network \(\mathcal{C}_{\theta}\) treats sparse observations as anchors and recovers their missing local supports to produce an initial dense set \(P_0\). The refiner \(\mathcal{R}_{\phi}\) then regularizes its point distribution through distribution-aware flow matching~\cite{lipman2023flow,liu2026pufm}.

\begin{figure}[t]
  \centering
   \includegraphics[width=\linewidth]{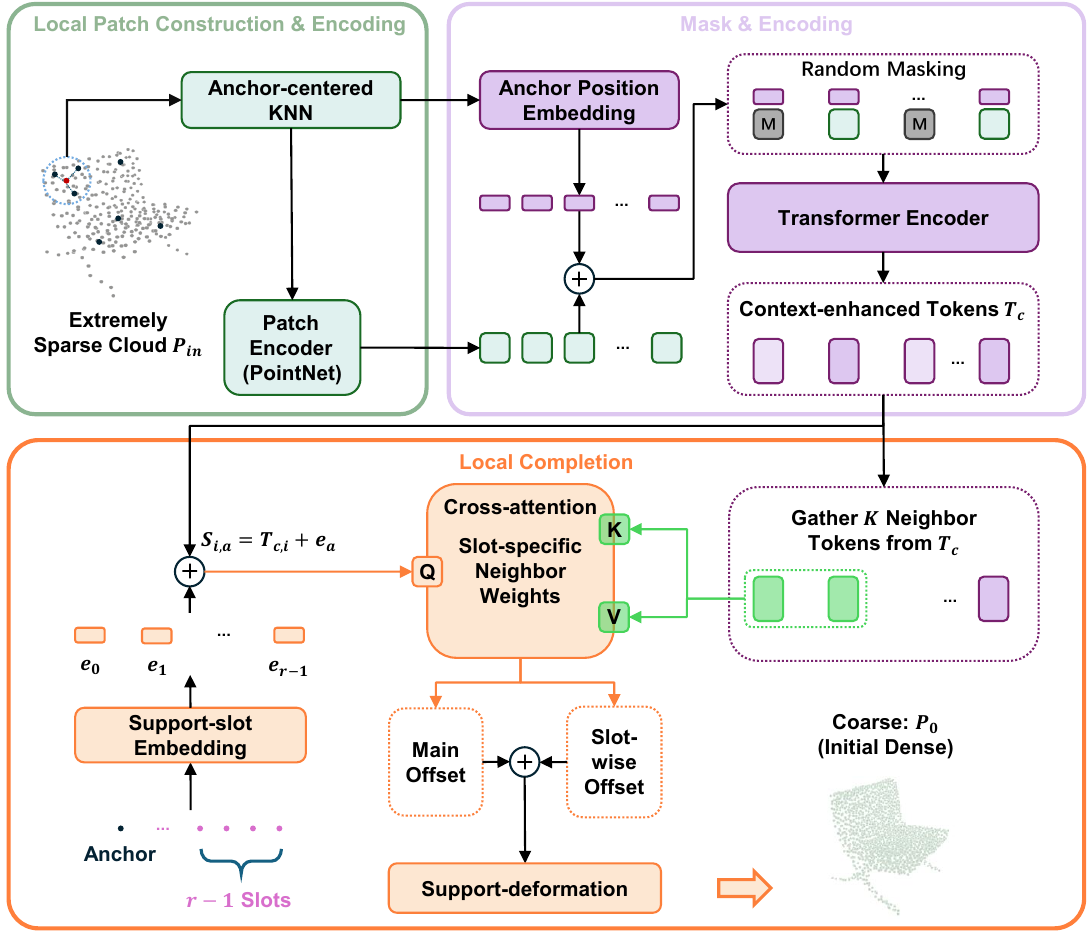}
   \caption{Stage-I PLSC. It encodes sparse-input KNN patches, models masked cross-anchor context, and predicts cross-patch support-slot offsets to produce $P_0$.}
    \label{figure:stage_1}
\end{figure}

\subsection{Point-anchored Local Support Completion}
\label{sections:point-anchored_local_support_completion}

The first stage performs point-anchored local support completion (PLSC). Rather than expanding point-wise features into coordinates or relying on local interpolation, PLSC treats each sparse observation as an anchor and assigns multiple support slots to recover nearby surface samples. As shown in Figure~\ref{figure:stage_1}, the completion network \(\mathcal{C}_{\theta}\) comprises anchor-centered patch encoding, masked anchor-context modeling, and support-slot cross-patch completion.

\paragraph{Anchor-centered Patch Encoding.}
For each anchor \(p_i\in P_{\mathrm{in}}\), we query its \(K\)-nearest neighbors
\(\mathcal{N}_i^{\mathrm{in}}=\{p_{ij}\}_{j=1}^{K}\)~\cite{qi2017pointnet++}
and express the local patch by anchor-relative offsets
\(\Delta p_{ij}=p_{ij}-p_i\).
We construct a scale- and direction-aware descriptor from normalized offsets, unit directions, relative distances, and coordinate norms, and encode it with a PointNet-style network~\cite{qi2017pointnet}:
\(T_i=\operatorname{PatchEnc}\!\left(\operatorname{Desc}\!\left(\{\Delta p_{ij},p_{ij}\}_{j=1}^{K}\right)\right)\).
The resulting token \(T_i\) summarizes the local geometric evidence around anchor \(p_i\).

\paragraph{Masked Anchor-context Modeling.}
To predict anchor support slots, we add an anchor positional embedding \(E_i^{\mathrm{pos}}=f_{\mathrm{pos}}(p_i)\). During training, we randomly replace a subset of patch tokens \(T_i\) with a learnable mask token, yielding \(\widetilde{T}_i\), while keeping the positional embedding \(E_i^{\mathrm{pos}}\) unchanged~\cite{yu2022point,pang2023masked}. A Transformer encoder~\cite{vaswani2017attention} then produces context-enhanced anchor tokens:
\begin{equation}
T_c=\{T_{c,i}\}_{i=1}^{N_s}
=
\operatorname{Transformer}
\left(
\{\widetilde{T}_i+E_i^{\mathrm{pos}}\}_{i=1}^{N_s}
\right).
\end{equation}
Unlike masked patch reconstruction, masking here regularizes cross-anchor reasoning; dense points are subsequently generated from support slots attached to the observed anchors.

\paragraph{Support-slot Cross-patch Completion.}
PLSC attaches \(r\) support slots to each context-enhanced anchor token \(T_{c,i}\), as illustrated in Figure~\ref{figure:stage_1}. Slot \(a=0\) preserves the observed anchor, whereas slots \(a=1,\ldots,r-1\) predict its missing local supports. A learned slot embedding \(e_a\in\mathbb{R}^{H}\), shared across anchors, defines
\begin{equation}
S_{i,a}=T_{c,i}+e_a \quad a=0,1,\ldots,r-1.
\end{equation}
slot embeddings distinguish hypotheses around each anchor and prevent prediction collapse.

For each non-anchor slot, we gather the \(K\) neighboring context tokens \(\{T_{c,ij}\}_{j=1}^{K}\) of \(p_i\). Cross-patch attention~\cite{vaswani2017attention} weights their contributions to the slot:
\begin{equation}
w_{i,a,j}
=
\operatorname{Softmax}_{j}
\left(
\frac{Q_s(S_{i,a})^\top K_s(T_{c,ij})}{\sqrt{d_k}}
+
b_{a,j}
\right).
\end{equation}
The slot feature aggregates the corresponding geometry-augmented values:
\begin{equation}
G_{i,a}
=
\operatorname{LN}
\left(
S_{i,a}
+
\sum_{j=1}^{K}
w_{i,a,j}V_s(T_{c,ij}+\psi_{ij})
\right),
\end{equation}
where \(\psi_{ij}\) encodes the relative geometry of anchor \(p_i\) and neighbor \(p_{ij}\). 

Reusing the same attention weights, we obtain a geometry-aware base direction from the neighbor offsets: \(\bar{d}_{i,a}=\sum_{j=1}^{K}w_{i,a,j}\Delta p_{ij}\). This shared weighting couples contextual feature aggregation with geometric displacement estimation. The decoded feature then predicts the slot displacement by combining a main offset with an additional slot-wise offset:
\begin{equation}
d_{i,a}
=
\operatorname{sigmoid}(h_\alpha(G_{i,a}))\,\bar{d}_{i,a}
+
\lambda_c \xi_i \tanh(h_c(G_{i,a})),
\end{equation}
where \(\xi_i\) is the local spacing and \(\lambda_c\) controls the completion range. The support-deformation block further applies \(L_{\mathrm{ref}}\) residual updates: \( d_{i,a}^{\star}=d_{i,a}+\sum_{l=1}^{L_{\mathrm{ref}}}\Delta d_{i,a}^{l}
\). The completed support is \(\hat{p}_{i,a}=p_i+d_{i,a}^{\star}\), with \(\hat{p}_{i,0}=p_i\). Aggregating all slots yields
\begin{equation}
P_0
=
\left\{
\hat{p}_{i,a}
\mid
i=1,\ldots,N_s,\;
a=0,\ldots,r-1
\right\},
\end{equation}
which preserves each observed anchor and completes \(r-1\) context-conditioned supports around it.

\paragraph{Support Completion Loss.}
We supervise the initial completion $P_0$ with the dense ground truth $P_{\mathrm{GT}}$ using $\mathcal{L}_{\mathrm{cd}}=\operatorname{CD}(P_0,P_{\mathrm{GT}})$.
To constrain excessive support deformation, we regularize the accumulated residual updates:
\begin{equation}
\delta_{i,a}^{\mathrm{res}}
=
\sum_{l=1}^{L_{\mathrm{ref}}}\Delta d_{i,a}^{l},
\quad
\mathcal{L}_{\mathrm{res}}
=
\frac{1}{N_s r}
\sum_{i=1}^{N_s}
\sum_{a=0}^{r-1}
\left\|\delta_{i,a}^{\mathrm{res}}\right\|_2^2,
\end{equation}
where $\delta_{i,0}^{\mathrm{res}}=0$ for the fixed anchor slot.
We further impose a weak FPS-cycle consistency loss to preserve the
input structure at the anchor scale:
\begin{equation}
\mathcal{L}_{\mathrm{fps}}
=
\operatorname{CD}\!\left(\operatorname{FPS}(P_0,N_s),P_{\mathrm{in}}\right).
\end{equation}
The overall completion objective is
\begin{equation}
\mathcal{L}_{\mathrm{comp}}
=
\mathcal{L}_{\mathrm{cd}}
+
\lambda_{\mathrm{res}}\mathcal{L}_{\mathrm{res}}
+
\lambda_{\mathrm{fps}}\mathcal{L}_{\mathrm{fps}}.
\end{equation}

\begin{figure}[t]
  \centering
  \includegraphics[width=\linewidth]{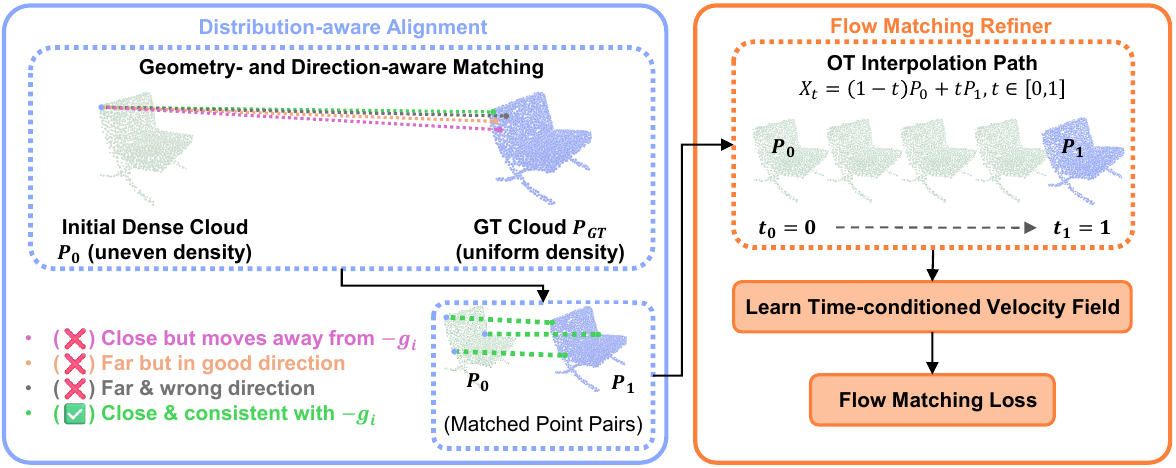}
  \caption{Stage-II DFMR. Distribution-aware Sinkhorn alignment constructs targets from $P_{\mathrm{GT}}$, and a time-conditioned velocity field refines $P_0$ into $P_{\mathrm{out}}$.}
\label{figure:stage_2}
\end{figure}

\subsection{Distribution-aware Flow Matching Refinement}
\label{sections:distribution-aware_flow_matching_refinement}
Although PLSC recovers the underlying surface, its output \(P_0\) may retain local distribution artifacts, such as clustering, density imbalance, and irregular layouts around thin structures and sharp edges. We therefore freeze \(\mathcal{C}_{\theta}\) and train
\(\mathcal{R}_{\phi}\) as a distribution-level residual corrector. As illustrated in Figure~\ref{figure:stage_2}, Distribution-aware Flow Matching Refinement (DFMR) constructs distribution-aware transport pairs and learns a time-conditioned velocity field to refine \(P_0\). During training, we perturb \(P_0\) with zero-mean Gaussian noise of variance \(\sigma_n^2\), yielding \(\widetilde{P}_0\).

\paragraph{Distribution-aware Sinkhorn Alignment.}
Because point clouds are unordered, direct point-wise supervision between $\widetilde{P}_0$ and $P_{\mathrm{GT}}$ is ill-defined (Liu et al., 2026). We construct transport pairs by aligning $X=\widetilde{P}_0=\{x_i\}_{i=1}^{N}$ with $Y=P_{\mathrm{GT}}=\{y_j\}_{j=1}^{N}$. For each pair, the geometric cost is $D_{ij}=\|x_i-y_j\|_2^2$. We further compute $g_i=\partial\mathcal{D}(X,Y)/\partial x_i$, where $\mathcal{D}$ denotes the Chamfer distance. we measure the alignment of each candidate displacement $y_j-x_i$ with the descent direction $-g_i$ as 
\begin{equation}
A_{ij}
=
\frac{(y_j-x_i)^\top(-g_i)}
{\|y_j-x_i\|_2\|g_i\|_2+\varepsilon}.
\end{equation}
The pairwise matching cost is
\begin{equation}
C_{ij}
=
w_{\mathrm{geo}}D_{ij}-\lambda_{\mathrm{dir}}A_{ij},
\end{equation}
where $w_{\mathrm{geo}}$ and $\lambda_{\mathrm{dir}}$ weight the geometric and directional terms, respectively. Collecting all entries gives $C=[C_{ij}]\in\mathbb{R}^{N\times N}$. We set $\lambda_{\mathrm{dir}}=0$ during  warm-up and gradually increase it. Sinkhorn matching (Cuturi, 2013) produces the transport plan \(\Pi=\mathrm{Sinkhorn}(C)\), followed by row-wise hard assignment:

\begin{equation}
m(i)=\arg\max_j\Pi_{ij},
\quad
x_i^1=y_{m(i)}.
\end{equation}
The resulting target $P_1=\{x_i^1\}_{i=1}^{N}$ defines the transport velocity $u_i^\star=x_i^1-x_i$.

\paragraph{Flow Matching Training.}
Given the source \(\widetilde{P}_0\) and its Sinkhorn-aligned target \(P_1\), we sample \(t=1-\cos(\tau\pi/2)\), where \(\tau\sim\mathcal{U}(0,1)\), and construct the linear transport path~\cite{lipman2023flow}:
\(X_t=(1-t)\widetilde{P}_0+tP_1\). Its point-wise target velocity is constant along the path, i.e., \(u_i^\star=x_i^1-x_i\). The time-conditioned refiner predicts \(\widehat{u}_i=v_{\phi,i}(X_t,t)\) and is optimized by
\begin{equation}
\mathcal{L}_{\mathrm{flow}}
=
\sum_{i=1}^{N}
\left\|
v_{\phi,i}(X_t,t)-u_i^\star
\right\|_2^2.
\end{equation}
We implement \(v_\phi\) with a time-conditioned PointNet~\cite{qi2017pointnet} that outputs one 3D velocity per point, and train DFMR using \(\mathcal{L}_{\mathrm{flow}}\) alone.

\begin{figure}[t]
  \centering
  \includegraphics[
    width=\linewidth
  ]{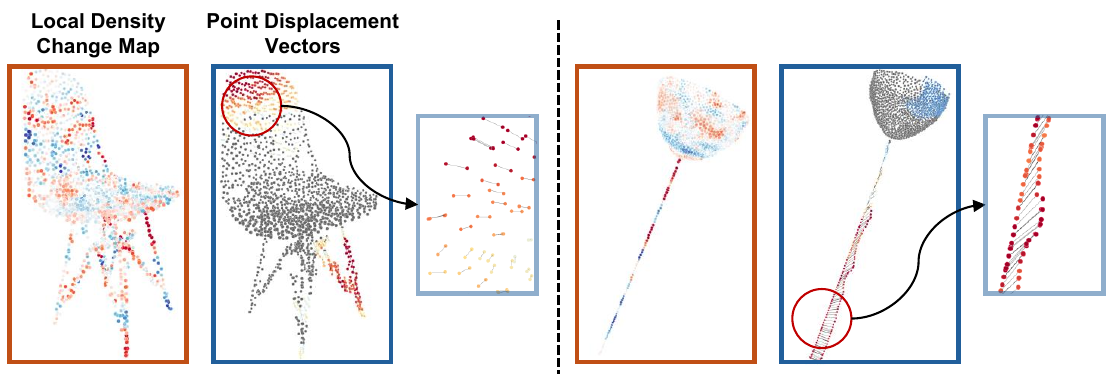}
\caption{Distribution-aware flow matching refinement (DFMR). The learned velocity field moves points in the completed cloud \(P_0\) from clustered or misplaced locations toward under-sampled regions, yielding a more balanced local distribution. Blue boxes show displacement vectors; orange boxes show the corresponding density changes.}
\label{figure:refinement}
\end{figure}

At inference, neither \(P_{\mathrm{GT}}\) nor Sinkhorn alignment is required. Starting from \(P^{(0)}=P_0\), we apply \(M\) Euler steps:
\begin{equation}
\begin{aligned}
P^{(m+1)}
&=
P^{(m)}
+
\frac{1}{M}
v_\phi\!\left(P^{(m)}, \frac{m}{M}\right),\\
&\quad
m=0,\ldots,M-1.
\end{aligned}
\end{equation}
The final output is \(P_{\mathrm{out}}=P^{(M)}\). The learned flow is designed to redistribute clustered or misplaced points while largely preserving the geometry recovered by PLSC. Figure~\ref{figure:refinement} illustrates the resulting point displacements, and Table~\ref{table:ablation_2} evaluates the effect of refinement on point uniformity and geometric accuracy.

\subsection{GeoHard}
\label{sections:difficulty-aware_sparse_input_protocol}
Standard upsampling benchmarks commonly construct sparse inputs using random sampling or FPS~\cite{yu2018pu,li2019pu,qian2021pu}. FPS favors broad spatial coverage. Real-world scans, including LiDAR and RGB-D scans, often exhibit sparse, noisy, and non-uniform sampling, with substantial loss of local support near occlusions, thin structures, and sharp edges. To model degradation beyond low point counts, we introduce \textbf{GeoHard}, an offline difficulty-aware protocol that selectively thins geometry-sensitive regions while retaining global coverage and sparse local anchors, producing hard yet recoverable inputs for robust training and controlled evaluation.

For each point $p_i$ in a dense cloud  $P_{\mathrm{GT}}=\{p_i\}_{i=1}^{N}$, GeoHard computes curvature, normal variation, and density difficulty over its $K$-NN neighborhood $\mathcal{N}_i^{\mathrm{GT}}=\{p_{ij}\}_{j=1}^{K}$:
\begin{equation}
\begin{alignedat}{2}
c_i &=
\frac{\lambda_i^1}
{\operatorname{tr}(\Sigma_i)+\epsilon},
&\hspace{0.8em}
d_i &= \left\|p_i-p_i^{(K)}\right\|_2,\\[-0.3ex]
\bar{n}_i &=
\frac{1}{K}
\sum_{j=1}^{K} n_{ij}
&\hspace{0.8em}
v_i &= 1-\left\|\bar{n}_i\right\|_2 ,
\end{alignedat}
\label{eq:cnd_score}
\end{equation}
where $\Sigma_i$ is the local covariance matrix,
$\lambda_i^1$ is its smallest eigenvalue, and
$p_i^{(K)}$ denotes the $K$-th neighbor of $p_i$.
Rank normalization, correlation-aware fusion, and local
smoothing yield a difficulty score $s_i\in[0,1]$; curvature
replaces normal variation when normals are unavailable.

The top $r_h$ fraction defines hard regions. GeoHard protects low-score coarse-voxel anchors for global coverage and high-score fine-voxel anchors inside hard regions for local recovery evidence. Points are ranked by
\begin{equation}
\pi_i=\gamma s_i+(1-\gamma)\zeta_i,\quad
\zeta_i\sim\mathcal{U}(0,1),
\end{equation}
and removed hierarchically: ordinary points first, coarse anchors second, and detail anchors last, until exactly $N_s$ points remain. The output is thus an exact subset with weakened support in difficult regions but retained recovery cues, as shown in Figure~\ref{figure:different_input}. GeoHard only constructs training and controlled-evaluation inputs; the model and inference remain unchanged. See Appendix~\ref{sec:geohard_complete_algorithm} for the full GeoHard algorithm.

\begin{table*}[t]
  \centering

  \begingroup
  \fontsize{9}{10.5}\selectfont

  \setlength{\tabcolsep}{1.7pt}
  \renewcommand{\arraystretch}{1.08}

  \def\tabvenue#1{%
    \if\relax\detokenize{#1}\relax
    \else
      ~{\itshape[#1]}%
    \fi
  }
  \def\tabmethod#1#2{\mbox{#1\tabvenue{#2}}}

  \begin{tabular}{@{}l*{16}{c}@{}}
    \toprule
    \multirow{3}{*}{Method}
    & \multicolumn{8}{c}{$8\times$}
    & \multicolumn{8}{c}{$16\times$} \\
    \cmidrule(lr){2-9}
    \cmidrule(lr){10-17}

    & CD$\downarrow$
    & HD$\downarrow$
    & P2F$\downarrow$
    & \multicolumn{5}{c}{$U@p\downarrow$}
    & CD$\downarrow$
    & HD$\downarrow$
    & P2F$\downarrow$
    & \multicolumn{5}{c}{$U@p\downarrow$} \\
    \cmidrule(lr){5-9}
    \cmidrule(lr){13-17}

    & & &
    & 0.4 & 0.6 & 0.8 & 1.0 & 1.2
    & & &
    & 0.4 & 0.6 & 0.8 & 1.0 & 1.2 \\
    \midrule

    \tabmethod{PU-Flow}{IEEE TVCG 2023}
    & 1.50 & 1.17 & 3.60
    & 0.931 & 1.102 & 1.374 & 1.584 & 1.886
    & 0.99 & 1.12 & 3.35
    & 1.448 & 1.957 & 2.423 & 2.851 & 3.207 \\

    \tabmethod{RepKPU}{CVPR 2024}
    & 1.22 & 1.15 & 3.14
    & 0.370 & 0.507 & 0.909 & 1.142 & 1.275
    & 0.83 & 0.99 & 2.86
    & 0.655 & 1.630 & 2.724 & 3.354 & 3.644 \\

    \tabmethod{SPU-IMR}{AAAI 2025}
    & 1.75 & 2.08 & 7.21
    & 0.353 & 0.298 & 0.423 & 0.503 & \textbf{0.517}
    & 1.35 & 3.22 & 5.38
    & 1.811 & 2.305 & 2.570 & 2.759 & 2.934 \\

    \tabmethod{PUNO}{AAAI 2026}
    & 1.26 & 1.05 & 3.04
    & 0.273 & 0.303 & 0.450 & 0.491 & 0.586
    & 0.87 & 1.14 & 3.00
    & 0.677 & 0.946 & 1.280 & 1.425 & 1.541 \\

    \tabmethod{PUFM}{AAAI 2026}
    & 1.75 & 2.58 & 6.34
    & 0.268 & 0.301 & 0.435 & 0.489 & 0.583
    & 1.21 & 2.56 & 5.88
    & 0.661 & 0.933 & 1.241 & 1.412 & 1.526 \\

    \tabmethod{\textbf{Ours}}{}
    & \textbf{0.98}
    & \textbf{0.87}
    & \textbf{2.76}
    & \textbf{0.263}
    & \textbf{0.298}
    & \textbf{0.420}
    & \textbf{0.487}
    & 0.580
    & \textbf{0.65}
    & \textbf{0.77}
    & \textbf{2.57}
    & \textbf{0.645}
    & \textbf{0.920}
    & \textbf{1.202}
    & \textbf{1.398}
    & \textbf{1.510} \\

    \bottomrule
  \end{tabular}
  \endgroup

\caption{Quantitative comparison on processed ShapeNet at \(8\times\) and \(16\times\) upsampling. Units are \(\times 10^{-4}\) for CD and \(\times 10^{-3}\) for HD and P2F. \(U@p\) denotes the PU-GAN-style Uniformity score at patch ratio \(p\); lower values are better.}
\label{table:comparison}
\end{table*}

\begin{figure*}[t]
  \centering
  \includegraphics[width=\linewidth]{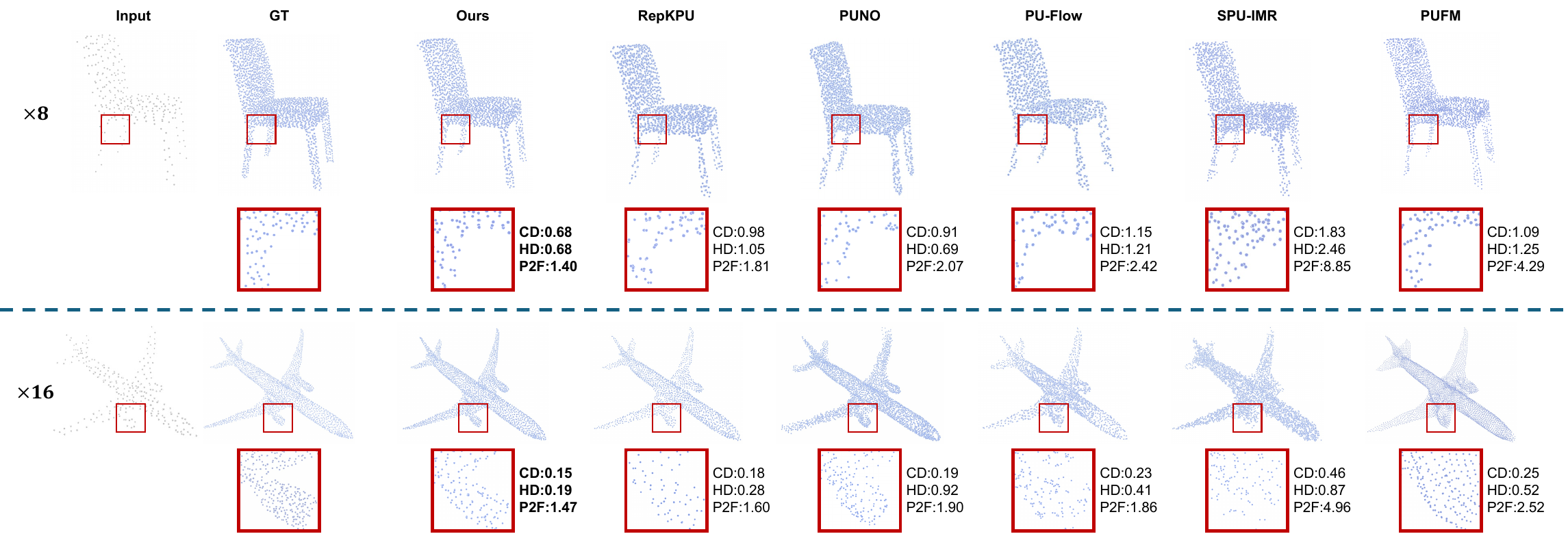}
\caption{Qualitative comparison on processed ShapeNet under \(8\times\) and \(16\times\) upsampling. AnchorFlowNet recovers more complete local structures with fewer distortions and more uniform point distributions. Red boxes show zoomed-in regions; CD/HD/P2F are reported for each result.}
\label{figure:comparison}
\end{figure*}

\section{Experiments}
\label{sections:experiments}
\subsection{Experimental Setup}
\label{sections:experimental_setup}
\paragraph{Implementation Details.}
We train AnchorFlowNet in two stages with Adam
(\(\mathrm{lr}=10^{-4}\), seed 21) on one NVIDIA L40S GPU. In Stage I, we train the \(8\times\) PLSC model for 32 epochs with \(K=16\) and a batch size of 16. We train the \(16\times\) model for 64 epochs with \(K=48\) and a batch size of 8. PLSC employs 128-dimensional features, three Transformer blocks, four heads, and a 0.2 mask ratio. In Stage II, we freeze PLSC and train DFMR for 32 epochs using 64-sample (\(8\times\)) and 4-sample (\(16\times\)) batches. StepLR halves the learning rate every 8 epochs for PLSC and every 4 epochs for DFMR. DFMR is optimized solely with the flow-matching loss and uses hard Sinkhorn assignment with a temperature of 0.05 and 30 iterations. We set
\(\lambda_{\mathrm{dir}}=0\) during the first epoch and linearly increase it to 0.1 over the following four epochs. For GeoHard-aware \(8\times\) training, we fine-tune PLSC for 64 epochs while linearly increasing the hard-batch ratio from 0.1 to 0.5 over the first 32 epochs. Inference uses five Euler steps.

\paragraph{Datasets.}
The processed ShapeNet benchmark~\cite{chang2015shapenet} contains 52,472 shapes from 55 categories. Using random seed 21, we split the shapes into training, validation, and test sets with proportions of 95\%, 2.5\%, and 2.5\%, respectively. Nested FPS first samples targets of 2,048 and 4,096 points for \(8\times\) and \(16\times\) upsampling, respectively, and then selects each 256-point input as an exact target subset. All pairs are centered at the input centroid and scaled by the maximum input radius. Training augmentation comprises random scaling, upright-axis rotation, mirroring, and translation.

For GeoHard evaluation at \(8\times\), we regenerate each 256-point input as an exact subset of the same target while retaining the original splits, normalization, point budget, and evaluation protocol. Its offline settings, including a 24-neighbor difficulty score, are shared across categories and detailed in Appendix~\ref{section:hyperparameter_configuration}. For real-scan generalization, we use all 581 scans from the ScanObjectNN~\cite{uy2019revisiting} test split for zero-shot evaluation. No ScanObjectNN data are used for training or model selection, and only no-reference metrics are reported because clean dense ground truth is unavailable.

\paragraph{Evaluation Metrics.}
On ShapeNet, we report Chamfer distance (CD)~\cite{fan2017point}, Hausdorff distance (HD)~\cite{huttenlocher1993comparing}, point-to-surface distance (P2F), and the multi-scale uniformity score \(U@p\)~\cite{li2019pu} at \(p\in\{0.4\%,0.6\%,0.8\%,1.0\%,1.2\%\}\). Stage-I ablations additionally use F-score \(F@\tau\), recall \(R@\tau\), and far-region recall \(\mathrm{FarR}@\tau\) at \(\tau\in\{0.01,0.02\}\). Since ScanObjectNN has no clean dense ground truth, we use the no-reference nearest-neighbor index (NNI)~\cite{clark1954distance} and Ripley \(L\)-function deviation score (RipleyAUC)~\cite{ripley1977modelling}. Appendix~\ref{section:metric_definitions} provides the metric definitions and reporting conventions.

\subsection{Main Results}
\label{sections:comparison}
Table~\ref{table:comparison} compares AnchorFlowNet with PU-Flow~\cite{mao2022pu}, RepKPU~\cite{Rong_2024_CVPR}, SPU-IMR~\cite{nie2025spu}, PUNO~\cite{xiao2026puno}, and PUFM~\cite{liu2026pufm}.
As PUFM is trained on patch level, we use the entire 256-point object as one patch for both 2,048- and 4,096-point outputs. At \(8\times\), AnchorFlowNet achieves CD, HD, and P2F values of \(0.98\), \(0.87\), and \(2.76\), respectively, corresponding to reductions of \(19.7\%\), \(17.1\%\), and \(9.2\%\) relative to the best baseline for each metric. It achieves the lowest \(U@p\) at \(p\in\{0.4\%,0.8\%,1.0\%\}\) and ties SPU-IMR at \(p=0.6\%\) at the reported precision. SPU-IMR achieves a lower uniformity error only at \(p=1.2\%\), with substantially larger geometric errors.
At \(16\times\), AnchorFlowNet ranks first on all eight metrics and reduces CD, HD, and P2F by \(21.7\%\), \(22.2\%\), and \(10.1\%\), respectively, relative to RepKPU. Figure~\ref{figure:comparison} shows more complete local structures and more regular point spacing at both upsampling ratios.

\subsection{Ablation Studies}
\paragraph{PLSC Ablation.}

\begin{table}[t]
\centering

\begingroup
\small
\setlength{\tabcolsep}{1.5pt}

\begin{tabular}{@{}lccccccc@{}}
\toprule
Variant
& CD$\downarrow$
& \multicolumn{3}{c}{@0.01$\uparrow$}
& \multicolumn{3}{c}{@0.02$\uparrow$} \\
\cmidrule(lr){3-5}
\cmidrule(lr){6-8}

& & F & Recall & FarR
& F & Recall & FarR \\
\midrule

Midpoint
& 1.67
& 0.2237 & 0.2045 & 0.0478
& 0.4910 & 0.4213 & 0.2025 \\

Local-only
& 1.17
& 0.3088 & 0.2306 & 0.0848
& 0.5818 & 0.4946 & 0.3457 \\

w/o Masking
& 1.05
& \textbf{0.3170} & 0.2552 & 0.1083
& 0.6241 & \textbf{0.5592} & 0.4271 \\

Full PLSC
& \textbf{0.98}
& 0.3105 & \textbf{0.2565} & \textbf{0.1141}
& \textbf{0.6271} & 0.5579 & \textbf{0.4477} \\

\bottomrule
\end{tabular}
\endgroup

\caption{Stage-I PLSC ablation under \(8\times\) upsampling. "Full PLSC" denotes the complete first Stage before DFMR. CD CD is reported in units of \(\times 10^{-4}\).}
\label{table:ablation_1}
\end{table}

Table~\ref{table:ablation_1} validates the design of PLSC by progressively upgrading midpoint interpolation to learned local completion, cross-patch completion, and masked context modeling. Replacing interpolation with local-only completion reduces CD from 1.67 to 1.17 and improves \(\mathrm{FarR}@0.01\) from 0.0478 to 0.0848, demonstrating that support generation is more effective than densifying between sparse observations. Cross-patch completion further lowers CD to 1.05 and raises \(\mathrm{FarR}@0.02\) from 0.3457 to 0.4271, indicating that neighboring anchors provide complementary cues when local evidence is insufficient. With masked context modeling, the final model achieves the best CD, recall and far-region recall. Overall, PLSC reduces CD by 41.3\% and improves \(\mathrm{FarR}@0.01\) by 138.7\% over midpoint interpolation, supporting our view of EPU as point-anchored local support recovery rather than interpolation-based densification.

\paragraph{DFMR Ablation.}

\begin{table}[t]
  \centering

  \begingroup
  \fontsize{9}{10.5}\selectfont

  \setlength{\tabcolsep}{1.5pt}
  \renewcommand{\arraystretch}{1.08}

  \begin{tabular*}{\columnwidth}{
    @{\extracolsep{\fill}}lccccc@{}
  }
    \toprule
    \multicolumn{6}{c}{\textit{(a) Overall metrics}} \\
    \midrule

    Variant
    & CD$\downarrow$
    & HD$\downarrow$
    & P2F$\downarrow$
    & $\overline{U}_{\mathrm{all}}\downarrow$
    & $\overline{U}_{\mathrm{W10}}\downarrow$ \\
    \midrule

    w/o DFMR (\(P_0\))
    & 0.98
    & 0.87
    & \textbf{2.74}
    & 0.416
    & 2.505 \\

    w/ DFMR (\(P_{\mathrm{out}}\))
    & \textbf{0.98}
    & \textbf{0.87}
    & 2.76
    & \textbf{0.410}
    & \textbf{2.432} \\

    \bottomrule
  \end{tabular*}

  \vspace{3pt}

  \begin{tabular*}{\columnwidth}{
    @{\extracolsep{\fill}}ccccc@{}
  }
    \toprule
    \multicolumn{5}{c}{\textit{(b) Uniformity across patch ratios}} \\
    \midrule

    \(p\) (\%)
    & \multicolumn{2}{c}{All patches}
    & \multicolumn{2}{c}{Worst \(10\%\)} \\
    \cmidrule(lr){2-3}
    \cmidrule(lr){4-5}

    & \(P_0\)
    & \(P_{\mathrm{out}}\)
    & \(P_0\)
    & \(P_{\mathrm{out}}\) \\
    \midrule

    0.4
    & 0.267
    & \textbf{0.263}
    & 1.869
    & \textbf{1.797} \\

    0.6
    & 0.306
    & \textbf{0.298}
    & 2.071
    & \textbf{1.994} \\

    0.8
    & 0.426
    & \textbf{0.420}
    & 2.534
    & \textbf{2.457} \\

    1.0
    & 0.493
    & \textbf{0.487}
    & 2.765
    & \textbf{2.697} \\

    1.2
    & 0.587
    & \textbf{0.580}
    & 3.289
    & \textbf{3.215} \\

    \bottomrule
  \end{tabular*}
  \endgroup

\caption{DFMR ablation at \(8\times\) upsampling. (a) Geometry and mean uniformity error. (b) Uniformity error on all patches and on the same worst \(10\%\) selected from \(P_0\) at each scale. CD is in units of \(10^{-4}\), HD and P2F in units of \(10^{-3}\).}

\label{table:ablation_2}
\end{table}

With Stage I frozen, we compare \(P_0\) with the refined output \(P_{\mathrm{out}}\). DFMR improves uniformity at all five patch ratios (Table~\ref{table:ablation_2}). The mean uniformity error across scales, \(\overline{U}_{\mathrm{all}}\), falls from 0.416 to 0.410 (1.4\%) over all patches. On the worst 10\% of patches in \(P_0\), \(\overline{U}_{\mathrm{W10}}\) falls from 2.505 to 2.432 (2.9\%). CD and HD remain at 0.98 and 0.87 at the reported precision, while P2F rises slightly from 2.74 to 2.76. Figure~\ref{figure:refinement} shows how DFMR redistributes clustered or misplaced points near thin structures.

\begin{table}[!htbp]
  \centering

  \begingroup
  \fontsize{9}{10.5}\selectfont

  \setlength{\tabcolsep}{0pt}
  \renewcommand{\arraystretch}{1.10}

  \begin{tabular*}{\columnwidth}{
    @{\extracolsep{\fill}}llcccc@{}
  }
    \toprule
    \multirow{2}{*}{Method}
    & \multirow{2}{*}{Training}
    & \multicolumn{2}{c}{FPS Test}
    & \multicolumn{2}{c}{GeoHard Test} \\
    \cmidrule(lr){3-4}
    \cmidrule(lr){5-6}

    & & CD$\downarrow$ & HD$\downarrow$
    & CD$\downarrow$ & HD$\downarrow$ \\
    \midrule

    \multirow{2}{*}{RepKPU}
    & ShapeNet
    & 1.22 & 1.15
    & 4.13 & 6.77 \\

    & $+$ GeoHard
    & 1.16 & 1.19
    & 1.80 & 4.28 \\

    \addlinespace[2pt]

    \multirow{2}{*}{PUNO}
    & ShapeNet
    & 1.26 & 1.05
    & 3.11 & 6.28 \\

    & $+$ GeoHard
    & 1.11 & 1.37
    & 1.88 & 3.72 \\

    \addlinespace[2pt]

    \multirow{2}{*}{AnchorFlowNet}
    & ShapeNet
    & \textbf{0.98} & \textbf{0.87}
    & 4.64 & 7.12 \\

    & $+$ GeoHard
    & 1.01 & 0.92
    & \textbf{1.39} & \textbf{2.85} \\

    \bottomrule
  \end{tabular*}
  \endgroup

\caption{Cross-architecture evaluation of GeoHard-aware training under \(8\times\) upsampling. Models trained with standard or GeoHard-augmented inputs are evaluated on both FPS and GeoHard test sets. CD and HD are reported in \(\times 10^{-4}\) and \(\times 10^{-3}\), respectively.}
\label{table:geohard}
\end{table}

\subsection{GeoHard Evaluation}
Table~\ref{table:geohard} evaluates GeoHard-aware training across architectures under matched settings. For AnchorFlowNet, it reduces GeoHard-test CD/HD from 4.64/7.12 to 1.39/2.85 (70.0\%/60.0\%) while only slightly changing FPS-test performance (0.98/0.87 to 1.01/0.92). RepKPU and PUNO also improve substantially on GeoHard inputs, confirming improved robustness to structure-sensitive sparsity without materially degrading standard performance.

\begin{figure}[t]
  \centering
  \includegraphics[width=\linewidth]{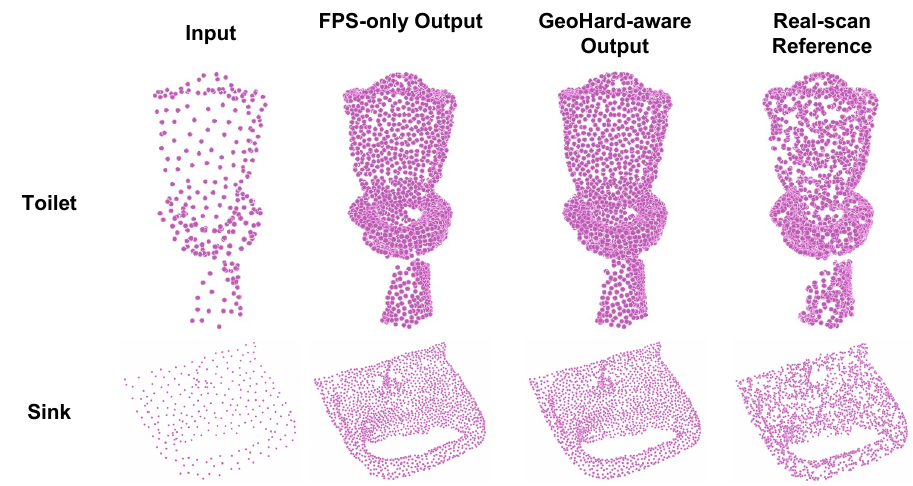}
\caption{Qualitative zero-shot results on ScanObjectNN. GeoHard-aware training yields more regular outputs than standard training; original scans are shown for reference.}
\label{figure:real-scan}
\end{figure}

\begin{table}[t]
  \centering
  \begingroup
  \small
  \setlength{\tabcolsep}{6pt}
  \renewcommand{\arraystretch}{1.12}

  \begin{tabular}{@{}llcc@{}}
  \toprule
  ShapeNet training & Stage & NNI$\uparrow$ & RipleyAUC$\downarrow$ \\
  \midrule
  --            & Original scan & 0.195018 & 2.318434 \\
  \midrule
  FPS-only      & PLSC          & 0.217404 & 2.206315 \\
  FPS-only      & PLSC + DFMR   & 0.217404 & 2.206042 \\
  \midrule
  GeoHard-aug.  & PLSC          & 0.230598 & 2.151131 \\
  GeoHard-aug.  & PLSC + DFMR   & \textbf{0.230727} & \textbf{2.149214} \\
  \bottomrule
  \end{tabular}
  \endgroup

\caption{Zero-shot \(8\times\) upsampling on ScanObjectNN.
The dash marks the original 2,048-point scans, evaluated directly
without a trained model. Each training group reports the PLSC output
before and after DFMR refinement.}
\label{table:scanobjectnn}
\end{table}

\subsection{Real-scan Generalization}
\label{sections:real-scan_generalization}
Following the protocol in Section~\ref{sections:experimental_setup}, we subsample each ScanObjectNN scan from 2,048 to 256 points and perform zero-shot \(8\times\) upsampling. Because clean dense ground truth is unavailable, we report no-reference NNI and RipleyAUC for the original scans and model outputs. GeoHard-aware training yields higher NNI and lower RipleyAUC than FPS-only training at both output stages (Table~\ref{table:scanobjectnn}), with visibly less clustering in the examples shown in Figure~\ref{figure:real-scan}.

\section{Conclusion}
\label{sections:conclusion}
We presented AnchorFlowNet for EPU, combining point-anchored local support completion with distribution-aware flow refinement. GeoHard provides hard yet recoverable inputs for robust training and evaluation. AnchorFlowNet improves fidelity and uniformity on ShapeNet. In zero-shot tests on ScanObjectNN, GeoHard-aware training yields more regular point distributions. Future work will explore efficient task-aware transport and learning from real scans with limited supervision.

\bibliography{aaai2027}

\clearpage
\input{appendix}

\end{document}

%% file: appendix.tex
\appendix
\twocolumn[
  {\centering\Large\bfseries APPENDIX\par}
  \vspace{1.5\baselineskip}
]

\section{GeoHard Protocol}
\label{section:geohard_protocol}
Standard FPS preserves broad spatial coverage and representative anchors, making point-count reduction alone insufficient to capture the structure-sensitive degradation considered in EPU. We therefore introduce GeoHard, an offline difficulty aware protocol that selectively thins geometry-sensitive regions while prioritizing coarse global anchors and sparse local detail anchors. Under a fixed point budget, GeoHard produces hard yet recoverable inputs for training and controlled evaluation. 

GeoHard consists of three steps. First, we compute a curvature–normal–density (CND) difficulty score for every point. Second, we construct coarse support anchors and high-difficulty detail anchors to preserve global coverage and sparse local evidence. Finally, we remove points according to their difficulty scores under a hierarchical anchor-protection rule. The complete procedure is described below.

\subsection{Complete Algorithm}
\label{sec:geohard_complete_algorithm}
The implementation is summarized in Algorithm ~\ref{algorithm:geohard_protocol}; the mathematical definitions used by each step are given below.

\begin{algorithm*}[t]
\caption{GeoHard Difficulty-Aware Sparse-Input Construction}
\label{algorithm:geohard_protocol}
\small
\textbf{Input}: Dense cloud $P=\{p_i\}_{i=1}^{N}$ with $N\geq2$, optional unit normals
$\{n_i\}_{i=1}^{N}$, and target size $N_s$ with $1\leq N_s\leq N$\\
\textbf{Parameters}: Neighborhood size $K$; cue weights
$w_c,w_n,w_{\mathrm{den}}$; correlation threshold $\tau_{\mathrm{corr}}$;
hard-region ratio $r_h$; detail-anchor ratio $r_d$; minimum detail anchors
$m_d$; voxel resolutions $G_c,G_d$; smoothing strength
$\lambda_{\mathrm{sm}}$; difficulty strength $\gamma$\\
\textbf{Output}: Sparse cloud $P_{\mathrm{in}}\subseteq P$ with
$|P_{\mathrm{in}}|=N_s$
\begin{algorithmic}[1]

\STATE $\bar K\leftarrow\min(\max(2,K),N)$; construct neighborhoods
$\{\mathcal{N}_i\}_{i=1}^{N}$ using $\bar K$ returned points, including $p_i$

\FOR{$i=1,\ldots,N$}
    \STATE Compute covariance $\Sigma_i$ and raw cues
    $(c_i^{\mathrm{raw}},v_i^{\mathrm{raw}},d_i^{\mathrm{raw}})$
    \STATE Set $v_i^{\mathrm{raw}}\leftarrow c_i^{\mathrm{raw}}$
    if normals are unavailable
\ENDFOR

\STATE $(\hat c,\hat v,\hat d)\leftarrow
\mathcal{R}(c^{\mathrm{raw}},v^{\mathrm{raw}},d^{\mathrm{raw}})$;
$W\leftarrow w_c+w_n+w_{\mathrm{den}}$
\STATE $\rho_{cv}\leftarrow
\rho_{\mathrm{S}}(c^{\mathrm{raw}},v^{\mathrm{raw}})$

\IF{$\rho_{cv}\geq\tau_{\mathrm{corr}}$}
    \STATE $g\leftarrow\mathcal{R}\!\left((\hat c+\hat v)/2\right)$
    \STATE $s_i^{(0)}\leftarrow
    \big((w_c+w_n)g_i+w_{\mathrm{den}}\hat d_i\big)/W$
\ELSE
    \STATE $s_i^{(0)}\leftarrow
    \big(w_c\hat c_i+w_n\hat v_i+w_{\mathrm{den}}\hat d_i\big)/W$
\ENDIF

\STATE $s\leftarrow
\mathcal{R}\!\left(
\operatorname{Smooth}
(s^{(0)},\{\mathcal{N}_i\},\lambda_{\mathrm{sm}})
\right)$

\STATE Normalize the bounding box of $P$ and compute voxel IDs
$u_i^c$ and $u_i^d$ at resolutions $G_c$ and $G_d$
\STATE $\mathcal{H}\leftarrow
\{i\mid s_i\geq\operatorname{Quantile}_{1-r_h}(s)\}$

\STATE $\mathcal{A}_c\leftarrow$ lowest-score point in each occupied
coarse voxel
\STATE $\mathcal{C}_d\leftarrow$ highest-score point of $\mathcal{H}$
in each occupied detail voxel

\STATE $M_d\leftarrow
\min\!\left(
\max\!\left(m_d,\lceil r_d|\mathcal{H}|\rceil\right),
|\mathcal{C}_d|,N_s
\right)$
\STATE $\mathcal{A}_d\leftarrow
\operatorname{Top}_{M_d}(\mathcal{C}_d;s)$

\STATE Initialize $\ell_i\leftarrow0$;
set $\ell_i\leftarrow1$ for $i\in\mathcal{A}_c$ and
$\ell_i\leftarrow2$ for $i\in\mathcal{A}_d$

\STATE Sample $\zeta_i\sim\mathcal{U}(0,1)$ and
$\eta_i\sim\mathcal{U}(0,10^{-9})$
\STATE $\pi_i\leftarrow
\gamma s_i+(1-\gamma)\zeta_i+\eta_i$;
let $\mathcal{O}$ be indices sorted by descending $\pi_i$

\STATE $\mathcal{S}\leftarrow\{1,\ldots,N\}$

\FOR{$q=0,1,2$}
    \FOR{$i\in\mathcal{O}$}
        \IF{$|\mathcal{S}|>N_s$ and $i\in\mathcal{S}$ and $\ell_i\leq q$}
            \STATE $\mathcal{S}\leftarrow\mathcal{S}\setminus\{i\}$
        \ENDIF
    \ENDFOR
\ENDFOR

\STATE \textbf{return}
$P_{\mathrm{in}}\leftarrow\{p_i\mid i\in\mathcal{S}\}$

\end{algorithmic}
\end{algorithm*}

\paragraph{Local neighborhoods.}
Let $P=\{p_i\}_{i=1}^{N}\subset\mathbb{R}^{3}$ denote a dense target point cloud, optionally accompanied by unit normals $\{n_i\}_{i=1}^{N}$. For each point $p_i$, let $\bar K=\min(\max(2,K),N)$ and query a local neighborhood $\mathcal{N}_i$ containing $\bar K$ returned points, including $p_i$ itself. Under the default setting and normal dataset sizes, $\bar K=K=24$, consisting of the query point and 23 non-self neighbors. Let
\begin{equation}
\mu_i=\frac{1}{\bar K}\sum_{j\in\mathcal{N}_i}p_j
\end{equation}
be the neighborhood centroid. We compute the local covariance matrix as
\begin{equation}
\Sigma_i=\frac{1}{\bar K-1}\sum_{j\in\mathcal{N}_i}(p_j-\mu_i)(p_j-\mu_i)^{\top}+\epsilon_{\mathrm{cov}} I,
\label{eq:geohard_cov}
\end{equation}
where $\epsilon_{\mathrm{cov}}=10^{-10}$ is used for covariance regularization; the implementation uses $\varepsilon_{\mathrm{num}}=10^{-12}$ in scalar denominators. Let $\lambda_{i,1}\leq\lambda_{i,2}\leq\lambda_{i,3}$ be the eigenvalues of $\Sigma_i$.

\paragraph{Curvature, normal variation, and density difficulty.}
The raw curvature cue is
\begin{equation}
c_i^{\mathrm{raw}}=\frac{\lambda_{i,1}}{\max(\lambda_{i,1}+\lambda_{i,2}+\lambda_{i,3},\,\varepsilon_{\mathrm{num}})}.
\label{eq:geohard_curvature}
\end{equation}
When normals are available, the normal-variation cue is
\begin{equation}
v_i^{\mathrm{raw}}=1-\left\|\frac{1}{\bar K}\sum_{j\in\mathcal{N}_i}n_j\right\|_2.
\label{eq:geohard_normal}
\end{equation}
When normals are unavailable, we use $v_i^{\mathrm{raw}}=c_i^{\mathrm{raw}}$ as a stable geometric proxy. Let $r_{i,\bar K}$ be the distance from $p_i$ to the last returned point in its $\bar K$-point neighborhood. The density-difficulty cue is
\begin{equation}
d_i^{\mathrm{raw}}=r_{i,\bar K}.
\label{eq:geohard_density}
\end{equation}

\paragraph{Rank normalization.}
For a set of values $\{x_i\}_{i=1}^{N}$, define
\begin{equation}
\mathcal{R}(x)_i=\frac{\operatorname{rank}_{\mathrm{avg}}(x_i)-1}{N-1}\in[0,1],
\label{eq:rank_norm}
\end{equation}
where ranks use the conventional range $1,\ldots,N$ and average ranks are assigned to ties. We obtain $\hat c_i=\mathcal{R}(c^{\mathrm{raw}})_i$, $\hat v_i=\mathcal{R}(v^{\mathrm{raw}})_i$, and $\hat d_i=\mathcal{R}(d^{\mathrm{raw}})_i$.

\paragraph{Correlation-aware aggregation.}
We compute the Spearman correlation $\rho_{cv}=\rho_{\mathrm{S}}(c^{\mathrm{raw}},v^{\mathrm{raw}})$. If $\rho_{cv}<\tau_{\mathrm{corr}}$, the initial difficulty score is
\begin{equation}
s_i^{(0)}=\frac{w_c\hat c_i+w_n\hat v_i+w_{\mathrm{den}}\hat d_i}{w_c+w_n+w_{\mathrm{den}}}.
\label{eq:direct_cnd}
\end{equation}
Otherwise, we merge the geometric cues:
\begin{equation}
g_i=\mathcal{R}\left(\frac{\hat c_i+\hat v_i}{2}\right),\qquad
s_i^{(0)}=\frac{(w_c+w_n)g_i+w_{\mathrm{den}}\hat d_i}{w_c+w_n+w_{\mathrm{den}}}.
\label{eq:merged_cnd}
\end{equation}

\paragraph{Local score smoothing.}
For the non-self neighbors $\mathcal{N}_i^{-}=\mathcal{N}_i\setminus\{i\}$, let
\begin{align}
a_{ij}
&=\exp\left(-\frac{\|p_i-p_j\|_2^2}{\sigma^2}\right),\\
\bar s_i
&=\frac{\sum_{j\in\mathcal{N}_i^{-}}a_{ij}s_j^{(0)}}
{\max\!\left(\sum_{j\in\mathcal{N}_i^{-}}a_{ij},\,\varepsilon_{\mathrm{num}}\right)}.
\end{align}
where $\sigma$ is the median of the largest non-self neighborhood radii. We compute
\begin{equation}
s_i=\mathcal{R}\left(\frac{s_i^{(0)}+\lambda_{\mathrm{sm}}\bar s_i}{1+\lambda_{\mathrm{sm}}}\right).
\label{eq:smoothed_score}
\end{equation}

\paragraph{Hard regions and anchors.}
For voxelization, each coordinate is min--max normalized within the point-cloud bounding box, $\tilde p_i=(p_i-p_{\min})/\max_{\mathrm{elem}}(p_{\max}-p_{\min},10^{-12})$, and $\operatorname{vox}_{G}(p_i)$ is obtained by flooring and clipping $G\tilde p_i$ to $\{0,\ldots,G-1\}^3$.
Let $q_{1-r_h}$ be the $(1-r_h)$-quantile of the final scores. The hard-region candidate set is
\begin{equation}
\mathcal{H}=\{i\mid s_i\geq q_{1-r_h}\}.
\label{eq:hard_region}
\end{equation}
For every occupied voxel $u$ at coarse resolution $G_c$, we select
\begin{equation}
a_u^{c}=\arg\min_{i:\operatorname{vox}_{G_c}(p_i)=u}s_i.
\label{eq:coarse_anchor}
\end{equation}
For every occupied hard-region voxel at detail resolution $G_d$, we select
\begin{equation}
a_u^{d}=\arg\max_{i\in\mathcal{H}:\operatorname{vox}_{G_d}(p_i)=u}s_i.
\label{eq:detail_candidate}
\end{equation}
Let $\mathcal{C}_d$ be the detail candidates. The requested number of detail anchors is
\begin{equation}
M_d=\min\left(\max\left(m_d,\left\lceil r_d|\mathcal{H}|\right\rceil\right),|\mathcal{C}_d|,N_s\right).
\label{eq:num_detail_anchors}
\end{equation}
The $M_d$ candidates with the largest scores form $\mathcal{A}_d$.

\paragraph{Difficulty-aware thinning.}
For each point, the removal priority in the main formulation is
\begin{equation}
\pi_i=\gamma s_i+(1-\gamma)\zeta_i,\qquad \zeta_i\sim\mathcal{U}(0,1).
\label{eq:removal_priority}
\end{equation}
The implementation adds an independent infinitesimal jitter $\eta_i\sim\mathcal{U}(0,10^{-9})$ only to break exact ties before sorting. The protection is hierarchical: ordinary points are removed first, coarse anchors second, and detail anchors last. This procedure always returns exactly $N_s$ points for $1\leq N_s\leq N$.

\subsection{Hyperparameter Configuration}
\label{section:hyperparameter_configuration}

Table~\ref{table:geohard_hyperparameters} summarizes the default configuration. The same parameters are used for all ShapeNet categories without category-specific tuning.

\begin{table}[t]
\centering
\small
\caption{Default hyperparameters of the GeoHard protocol.}
\label{table:geohard_hyperparameters}
\begin{tabular}{lcc}
\toprule
Parameter & Symbol & Value \\
\midrule
Neighborhood size & $K$ & 24 \\
Curvature weight & $w_c$ & 0.50 \\
Normal-variation weight & $w_n$ & 0.30 \\
Density-difficulty weight & $w_{\mathrm{den}}$ & 0.20 \\
Geometry correlation threshold & $\tau_{\mathrm{corr}}$ & 0.75 \\
Score smoothing strength & $\lambda_{\mathrm{sm}}$ & 0.25 \\
Hard-region ratio & $r_h$ & 0.25 \\
Detail-anchor ratio & $r_d$ & 0.08 \\
Minimum detail anchors & $m_d$ & 8 \\
Coarse-grid resolution & $G_c$ & 8 \\
Detail-grid resolution & $G_d$ & 16 \\
Difficulty strength & $\gamma$ & 1.0 \\
Metadata grid resolutions & -- & 8, 16, 32 \\
Random seed & -- & 20260530 \\
\bottomrule
\end{tabular}
\end{table}

The cue weights are nonnegative with $w_c+w_n+w_{\mathrm{den}}>0$, and $\gamma\in[0,1]$. The grid resolutions $G_c=8$ and $G_d=16$ refer to voxel divisions along each spatial axis and are unrelated to the $8\times$ and $16\times$ upsampling ratios. At $\gamma=1$, the deletion order is determined by the GeoHard score, with only a negligible seeded perturbation for tied priorities. The generated sparse input is an exact subset of the corresponding dense target.

\subsection{Difficulty and Recoverability Analysis}
\label{sec:geohard_analysis}

GeoHard is designed to make local geometric recovery more challenging while retaining sufficient evidence for meaningful reconstruction. We therefore evaluate the protocol from two complementary perspectives: \emph{difficulty}, which measures whether geometry-sensitive points are preferentially removed, and \emph{recoverability}, which measures whether the protected global and local anchors remain available in the resulting sparse input.

Let $\mathcal{S}$ and $\mathcal{D}$ denote the retained and removed index sets, respectively. We first compute their mean difficulty scores:
\begin{equation}
\bar s_{\mathrm{keep}}
=
\frac{1}{|\mathcal{S}|}
\sum_{i\in\mathcal{S}}s_i,
\qquad
\bar s_{\mathrm{remove}}
=
\frac{1}{|\mathcal{D}|}
\sum_{i\in\mathcal{D}}s_i.
\end{equation}
Their difference defines the difficulty separation:
\begin{equation}
\Delta_s
=
\bar s_{\mathrm{remove}}
-
\bar s_{\mathrm{keep}}.
\label{eq:difficulty_separation}
\end{equation}
A larger positive $\Delta_s$ indicates that removed points are systematically more difficult than retained points and therefore reflects stronger difficulty-aware thinning.

We additionally report the hard-region retention ratio:
\begin{equation}
\rho_{\mathcal H}
=
\frac{|\mathcal{H}\cap\mathcal{S}|}
{|\mathcal{H}|},
\label{eq:hard_keep_ratio}
\end{equation}
which measures the fraction of high-difficulty points that remain in the sparse input. Under an identical point budget, a smaller $\rho_{\mathcal H}$ indicates that a larger proportion of geometry-sensitive points has been removed.

To characterize the spatial-distribution shift induced by thinning, we construct normalized dense and sparse voxel histograms, denoted by $p^R$ and $q^R$, at resolution $R$. Their Jensen--Shannon divergence is
\begin{align}
\operatorname{JS}_{R}
&=
\frac{1}{2}D_{\mathrm{KL}}(p^R\|m^R)
+
\frac{1}{2}D_{\mathrm{KL}}(q^R\|m^R),\\
m^R
&=
\frac{p^R+q^R}{2},
\end{align}
where $R\in\{8,16,32\}$. A larger $\operatorname{JS}_{R}$ indicates a stronger redistribution of point mass relative to the dense target. Unlike $\Delta_s$ and $\rho_{\mathcal H}$, this quantity does not directly measure geometric difficulty; rather, it describes the magnitude of the sampling-distribution change produced by the protocol.

Recoverability is assessed through the retention of the two protected anchor sets:
\begin{equation}
\rho_{\mathrm{coarse}}
=
\frac{|\mathcal{A}_c\cap\mathcal{S}|}
{|\mathcal{A}_c|},
\qquad
\rho_{\mathrm{detail}}
=
\frac{|\mathcal{A}_d\cap\mathcal{S}|}
{|\mathcal{A}_d|}.
\end{equation}
Here, $\rho_{\mathrm{coarse}}$ measures the preservation of coarse spatial support, whereas $\rho_{\mathrm{detail}}$ measures the preservation of sparse evidence within high-difficulty regions. These quantities characterize the availability of recovery cues rather than the reconstruction accuracy of a particular upsampling model.

\begin{table}[t]
\centering
\small
\caption{Difficulty and recoverability statistics under identical sparse-point budgets. Larger $\Delta_s$ and smaller $\rho_{\mathcal H}$ indicate stronger difficulty-aware thinning; $\mathrm{JS}_{16}$ measures the spatial-distribution shift at a $16^3$ voxel resolution. Higher anchor-retention ratios indicate better preservation of global support and local detail evidence. A dash denotes an anchor type not defined for FPS.}

\label{table:geohard_difficulty}
\begin{tabular}{lccccc}
\toprule
Protocol & $\Delta_s$ & $\rho_{\mathcal H}$ & $\rho_{\mathrm{coarse}}$ & $\rho_{\mathrm{detail}}$ & $\mathrm{JS}_{16}$ \\
\midrule
FPS & 0.0095 & 0.1225 & -- & -- & 0.3234 \\
GeoHard & 0.2230 & 0.0881 & 0.8646 & 0.9997 & 0.4042 \\
\bottomrule
\end{tabular}
\end{table}

Table~\ref{table:geohard_difficulty} reports the resulting statistics under identical sparse-point budgets. GeoHard produces a substantially larger difficulty separation than FPS, increasing $\Delta_s$ from $0.0095$ to $0.2230$. This result shows that FPS removes points with nearly the same average difficulty as those it retains, whereas GeoHard preferentially removes points with high geometry-aware difficulty scores. Consistently, GeoHard reduces the hard-region retention ratio from $0.1225$ to $0.0881$, indicating stronger suppression of geometry-sensitive local support.

GeoHard also produces a larger distributional shift at the intermediate voxel scale, with $\mathrm{JS}_{16}$ increasing from $0.3234$ for FPS to $0.4042$. This is expected because FPS primarily preserves broad spatial coverage, whereas GeoHard deliberately redistributes the retained samples away from difficult regions. Importantly, this stronger thinning does not eliminate the designated recovery cues: GeoHard retains $86.46\%$ of the coarse anchors and $99.97\%$ of the detail anchors. The near-complete preservation of detail anchors shows that, although most ordinary points in difficult regions are removed, sparse local evidence remains available. Meanwhile, the high coarse-anchor retention maintains broad spatial support across the shape.

Taken together, these results demonstrate the intended behavior of GeoHard: it creates a substantially stronger separation between removed and retained points and suppresses a larger fraction of hard-region samples than FPS, while preserving most global support anchors and nearly all local detail anchors. GeoHard therefore produces inputs that are more challenging in terms of local support recovery, yet remain recoverable through explicitly retained geometric evidence.

\subsection{Parameter Sensitivity}
\label{sec:parameter_sensitivity}

We study the sensitivity to the difficulty strength $\gamma$, hard-region ratio $r_h$, and detail-anchor ratio $r_d$ under $8\times$ upsampling. We vary one parameter at a time and keep all others at their defaults in Table~\ref{table:geohard_hyperparameters}. For each setting, we regenerate the GeoHard inputs, retrain only the refinement stage from the same frozen completion checkpoint, and evaluate on the matched GeoHard test split. This protocol isolates the effect of sparse-input construction from completion-stage variation.

\begin{table}[t]
\centering
\small
\caption{One-at-a-time sensitivity to $\gamma$, $r_h$, and $r_d$ under $8\times$ upsampling. The default is $(1.0,0.25,0.08)$ (center row of each block). CD is reported in $\times10^{-4}$, and HD/P2F in $\times10^{-3}$. Lower is better.}
\label{table:geohard_sensitivity}
\begin{tabular}{ccc|ccc}
\toprule
$\gamma$ & $r_h$ & $r_d$ & CD & HD & P2F \\
\midrule
0.0 & 0.25 & 0.08 & 1.38 & 2.25 & 3.18 \\
0.5 & 0.25 & 0.08 & 1.43 & 2.41 & 3.25 \\
1.0 & 0.25 & 0.08 & 1.39 & 2.85 & 2.74 \\
\midrule
1.0 & 0.15 & 0.08 & 1.74 & 3.18 & 3.79 \\
1.0 & 0.25 & 0.08 & 1.39 & 2.85 & 2.74 \\
1.0 & 0.35 & 0.08 & 1.58 & 3.04 & 3.38 \\
\midrule
1.0 & 0.25 & 0.04 & 1.81 & 3.25 & 3.84 \\
1.0 & 0.25 & 0.08 & 1.39 & 2.85 & 2.74 \\
1.0 & 0.25 & 0.12 & 1.58 & 3.01 & 3.41 \\
\bottomrule
\end{tabular}
\end{table}

Increasing $\gamma$ monotonically raises HD ($2.25\!\rightarrow\!2.41\!\rightarrow\!2.85$), confirming that stronger score-driven deletion creates more challenging worst-case neighborhoods. CD remains nearly unchanged, while P2F improves at $\gamma=1.0$. This suggests that the protected detail anchors partially offset aggressive thinning by retaining evidence near difficult surface regions. Since each configuration is trained once, we avoid drawing strong conclusions from the small non-monotonic changes in CD and P2F.

Both $r_h$ and $r_d$ exhibit a clear optimum at their default values. A small $r_h$ restricts the hard-region set $\mathcal{H}$ and leaves fewer difficult regions protected; a large $r_h$ increases the detail-anchor allocation through $M_d$ (Eq.~\eqref{eq:num_detail_anchors}), reducing coverage elsewhere. Similarly, a small $r_d$ under-protects difficult regions, whereas a large $r_d$ over-concentrates the fixed point budget on them. The default $(\gamma,r_h,r_d)=(1.0,0.25,0.08)$ therefore provides the best trade-off between challenging local sparsity and sufficient global/detail support.

\section{Evaluation Metrics and Reporting Conventions}
\label{section:metric_definitions}

For a given shape, let $P=\{x_i\}_{i=1}^{N}$ denote the predicted (upsampled) point set, $G=\{y_j\}_{j=1}^{M}$ the ground-truth point set, and $\mathcal{S}$ the ground-truth triangle-mesh surface. All coordinates are expressed in the same per-shape normalized frame. Consequently, the reported values are dimensionless in that normalized coordinate system, although CD and HD use squared distances whereas P2F uses an unsquared distance. Test-set results are obtained by first computing each metric per shape and then averaging across shapes. Any display scale factor, such as $\times10^{4}$ or $\times10^{3}$, is applied only after this averaging and is stated in the corresponding table caption.

CD, HD, P2F, U@$p$, and F-score use a reference point set or surface. NNI and RipleyAUC are auxiliary no-reference diagnostics used only when a clean dense reference is unavailable. They describe ambient-space point organization and should not be interpreted as substitutes for geometric fidelity metrics.

\paragraph{Chamfer Distance (CD).}
CD measures bidirectional point-to-point proximity using the mean squared nearest-neighbor distance in both directions \cite{fan2017point}:
\begin{equation}
\begin{aligned}
\mathrm{CD}(P,G)
&=\frac{1}{2}\Bigg(
\frac{1}{N}\sum_{x\in P}\min_{y\in G}\lVert x-y\rVert_2^{2} \\
&\qquad\quad+
\frac{1}{M}\sum_{y\in G}\min_{x\in P}\lVert x-y\rVert_2^{2}
\Bigg).
\end{aligned}
\end{equation}
Lower is better. We report $10^{4}\times\mathrm{CD}$.

\paragraph{Hausdorff Distance (HD).}
HD measures the worst bidirectional point-set deviation\cite{huttenlocher1993comparing}:
\begin{equation}
\begin{aligned}
\mathrm{HD}(P,G)=\max\Bigg\{&
\max_{x\in P}\min_{y\in G}\lVert x-y\rVert_2^{2},\\
&\max_{y\in G}\min_{x\in P}\lVert x-y\rVert_2^{2}
\Bigg\}.
\end{aligned}
\end{equation}
The implementation uses squared Euclidean nearest-neighbor distances, consistent with CD. Lower is better. We report $10^{3}\times\mathrm{HD}$.

\paragraph{Point-to-Surface Distance (P2F).}
P2F measures how closely the prediction adheres to the continuous ground-truth surface rather than only to a discrete sampling
\cite{yu2018pu}. For a predicted point $x$, define
\begin{equation}
d(x,\mathcal{S})
=\min_{T\in\mathcal{S}}\min_{q\in T}\lVert x-q\rVert_2,
\end{equation}
where $T$ ranges over the mesh triangles and the inner minimum is the exact point-to triangle distance. Then
\begin{equation}
\mathrm{P2F}(P,\mathcal{S})
=\frac{1}{N}\sum_{x\in P}d(x,\mathcal{S}).
\end{equation}
P2F uses an unsquared Euclidean distance. Lower is better, and we report
$10^{3}\times\mathrm{P2F}$.

The mesh is transformed once into the normalized evaluation frame using the same shape-specific alignment for every method. Any optional alignment refinement is determined from $G$ only, never from a method's prediction, so it cannot introduce method-specific fitting advantages. The resulting ground-truth-to-surface residual is reported separately as an evaluation-floor diagnostic.

\paragraph{Distribution Uniformity (U@$p$).}
We use the multi-scale patch uniformity score introduced with PU-GAN \cite{li2019pu}. Draw $S$ seed points $\{s_k\}_{k=1}^{S}$ from $G$ by farthest point sampling. For patch ratio $p$, let $\hat n=pN$ be the expected number of predicted points and let $r_k$ be the distance from $s_k$ to its $k$-th nearest ground-truth point, with $k=\mathrm{clip}(\mathrm{round}(pM),2,M)$ and the seed itself (at distance $0$) counted as the first. Define
\begin{equation}
S_k=\{x\in P:\lVert x-s_k\rVert_2\leq r_k\},
\qquad n_k=\lvert S_k\rvert .
\end{equation}
The count-imbalance term is
\begin{equation}
U_{\mathrm{imb}}(S_k)
=\frac{(n_k-\hat n)^2}{\hat n}.
\end{equation}
For $n_k\geq2$, define
\begin{align}
U_{\mathrm{clt}}(S_k)
&=\frac{1}{n_k}\sum_{x\in S_k}
\left(\frac{d_x-\hat d_k}{\hat d_k}\right)^2,\\
\hat d_k
&=\sqrt{\frac{2\pi r_k^2}{n_k\sqrt{3}}},
\end{align}
where $d_x$ is the nearest-neighbor spacing of $x$ within $S_k$, computed among the patch's predicted points and excluding the point itself; the seed is a ground-truth point and is not part of $S_k$. Patch membership is inclusive (the ``$\leq$'' in the definition of $S_k$ above), so predicted points lying exactly on the boundary $\lVert x-s_k\rVert_2=r_k$ are retained. For $n_k<2$, let $U_{\mathrm{clt}}(S_k)=c_{\mathrm{empty}}$ with the fixed penalty $c_{\mathrm{empty}}=1$, shared by all methods. The score is
\begin{equation}
\mathrm{U}@p
=\frac{1}{S}\sum_{k=1}^{S}
U_{\mathrm{imb}}(S_k)U_{\mathrm{clt}}(S_k).
\end{equation}
Lower is better. The reported patch ratios are
$0.4\%$, $0.6\%$, $0.8\%$, $1.0\%$, and $1.2\%$.

All remaining constants are fixed and shared by every method (Table~\ref{table:uap_constants}): we draw $S=\min(100,M)$ farthest-point seeds from $G$ (farthest point sampling initialized deterministically from point index~$0$, so the seed set is fixed and no random seed affects the score), and we apply a numerical floor $\varepsilon=10^{-12}$ to $\hat n$, $r_k^2$, and $\hat d_k$.

\begin{table}[t]
\centering\small
\caption{Reproducibility constants of the U@$p$ uniformity score, matching the evaluation code.}
\label{table:uap_constants}
\begin{tabular}{@{}lll@{}}
\toprule
Quantity & Symbol & Value / rule\\
\midrule
Seeds per shape & $S$ & $\min(100,M)$, FPS on $G$\\
Patch ratios & $p$ & $\{0.4,0.6,0.8,1.0,1.2\}\%$\\
Expected count & $\hat n$ & $pN$\\
GT patch size & $k$ & $\mathrm{clip}(\mathrm{round}(pM),2,M)$\\
Patch radius & $r_k$ & dist.\ to $k$-th nearest GT point\\
Membership & --- & $\lVert x-s_k\rVert_2\le r_k$ (inclusive)\\
Empty-patch penalty & $c_{\mathrm{empty}}$ & $1.0$ (if $n_k<2$)\\
Numerical floor & $\varepsilon$ & $10^{-12}$\\
\bottomrule
\end{tabular}
\end{table}

\paragraph{F-score ($F@\tau$).}
Let
$d(x,G)=\min_{y\in G}\lVert x-y\rVert_2$ and
$d(y,P)=\min_{x\in P}\lVert y-x\rVert_2$. For a threshold $\tau$ in the normalized coordinate system,
\begin{align}
\mathrm{Prec}@\tau
&=\frac{1}{N}\sum_{x\in P}
\mathbf{1}\!\left[d(x,G)\leq\tau\right],\\
\mathrm{Rec}@\tau
&=\frac{1}{M}\sum_{y\in G}
\mathbf{1}\!\left[d(y,P)\leq\tau\right].
\end{align}
Their harmonic mean is
\begin{equation}
F@\tau=
\begin{cases}
\dfrac{2(\mathrm{Prec}@\tau)(\mathrm{Rec}@\tau)}
{\mathrm{Prec}@\tau+\mathrm{Rec}@\tau},
& \mathrm{Prec}@\tau+\mathrm{Rec}@\tau>0,\\[6pt]
0, & \text{otherwise}.
\end{cases}
\end{equation}
Higher is better. When $\mathrm{Rec}@0.01$ is reported separately, it is the same recall term evaluated at $\tau=0.01$.

\paragraph{Far-region recall ($\mathrm{FarR}@\tau$).}
$\mathrm{FarR}@\tau$ is the recall term $\mathrm{Rec}@\tau$ restricted to a fixed, reproducible ground-truth subset, the \emph{far region}, which collects ground-truth points that lie away from the observed sparse anchors, where local support is weak. Let $P_{\mathrm{in}}$ denote the sparse input (anchor) set and let $d(y,P_{\mathrm{in}})=\min_{p\in P_{\mathrm{in}}}\lVert y-p\rVert_2$ be the distance from a ground-truth point $y$ to its nearest anchor. Given a far-region radius $\rho_{\mathrm{far}}$ in the normalized coordinate system, the far region is
\begin{equation}
G_{\mathrm{far}}=\{\,y\in G \mid d(y,P_{\mathrm{in}})>\rho_{\mathrm{far}}\,\},
\end{equation}
and the far-region recall at threshold $\tau$ is the recall term restricted to this subset,
\begin{equation}
\mathrm{FarR}@\tau
=\frac{1}{\lvert G_{\mathrm{far}}\rvert}
\sum_{y\in G_{\mathrm{far}}}
\mathbf{1}\!\left[d(y,P)\leq\tau\right].
\end{equation}
We set $\rho_{\mathrm{far}}=0.05$ and report $\mathrm{FarR}@\tau$ at $\tau\in\{0.01,0.02\}$. The anchor set $P_{\mathrm{in}}$, the ground truth $G$, the radius $\rho_{\mathrm{far}}$, and the normalization are identical for every method, so $G_{\mathrm{far}}$ is a fixed subset shared across all methods. Higher is better.

\paragraph{Nearest-Neighbor Index (NNI).}
For a predicted point set observed in a fixed $d$-dimensional window $W$ of measure $\lvert W\rvert$, define
\begin{equation}
\bar r_{\mathrm{obs}}
=\frac{1}{N}\sum_{i=1}^{N}
\min_{j\neq i}\lVert x_i-x_j\rVert_2,
\qquad
\lambda=\frac{N}{\lvert W\rvert}.
\end{equation}
Under a homogeneous Poisson process, the expected mean nearest-neighbor distance is
\begin{equation}
\bar r_{\mathrm{exp}}
=\frac{\Gamma(1+1/d)}{(\lambda v_d)^{1/d}},
\qquad
v_d=\frac{\pi^{d/2}}{\Gamma(d/2+1)}.
\end{equation}
The Clark--Evans index \cite{clark1954distance} is
\begin{equation}
\mathrm{NNI}=\frac{\bar r_{\mathrm{obs}}}{\bar r_{\mathrm{exp}}}.
\end{equation}
We use $d=3$ and compute both diagnostics in the input-radius-normalized frame (each point set is centered at the input centroid and divided by the input radius). The complete-spatial-randomness reference measure is the fixed volume $\lvert W\rvert=8$ of the corresponding $[-1,1]^3$ cube, so that $\lambda=N/\lvert W\rvert$. This reference window is identical for every shape and method; choosing $W$ from each prediction separately would make the comparison biased. Values near one are Poisson-like, values below one indicate clustering, and values above one indicate dispersion. In this diagnostic, a larger value indicates less local clustering, but it is not by itself a measure of geometric accuracy.

\paragraph{RipleyAUC.}
To characterize clustering over multiple radii, we estimate Ripley's
$K$-function \cite{ripley1977modelling}:
\begin{equation}
\widehat K(r)
=\frac{\lvert W\rvert}{N(N-1)}
\sum_{i=1}^{N}\sum_{j\neq i}
\omega_{ij}\,
\mathbf{1}\!\left[\lVert x_i-x_j\rVert_2\leq r\right],
\end{equation}
where $\omega_{ij}$ is a boundary-correction weight; our evaluation applies no edge
correction ($\omega_{ij}=1$), identically for all methods. The variance-stabilized function is
\begin{equation}
\widehat L(r)
=\left(\frac{\widehat K(r)}{v_d}\right)^{1/d}.
\end{equation}
For a homogeneous Poisson process, $L(r)=r$. We summarize the mean \emph{relative} multi-scale departure from that reference over a fixed radius set $\mathcal{R}=\{0.02,0.04,\dots,0.20\}$ (ten radii, spacing $0.02$):
\begin{equation}
\mathrm{RipleyAUC}
=\frac{1}{\lvert\mathcal{R}\rvert}\sum_{r\in\mathcal{R}}
\frac{\left\lvert\widehat L(r)-r\right\rvert}{\max(r,\varepsilon)}.
\end{equation}
The score is a simple mean of the per-radius relative deviations over the fixed radius set $\mathcal{R}$, shared by all methods (no separate integration). A lower value indicates a pattern closer to the Poisson reference across the evaluated scales; unlike NNI, it does not assign a universally preferred direction to regular inhibition. The reference volume $\lvert W\rvert=8$, the absence of edge correction ($\omega_{ij}=1$), and the fixed radius set $\mathcal{R}$ are identical for every method; these constants are summarized in Table~\ref{table:nni_ripley_params}.

\begin{table}[t]
\centering
\small
\caption{Reproduction parameters for the no-reference diagnostics
(NNI and RipleyAUC), taken from the real-scan evaluation code.}
\label{table:nni_ripley_params}

\begingroup
\setlength{\tabcolsep}{3pt}
\renewcommand{\arraystretch}{1.05}

\resizebox{\columnwidth}{!}{%
\begin{tabular}{@{}lll@{}}
\toprule
Quantity & Symbol & Value / rule\\
\midrule
Ambient dimension & $d$ & $3$\\
Metric frame & --- & radius-normalized and centered\\
Reference volume & $\lvert W\rvert$ & $8$ for $[-1,1]^3$\\
Intensity & $\lambda$ & $N/\lvert W\rvert=N/8$\\
Unit-ball volume & $v_3$ & $4\pi/3$\\
Edge correction & $\omega_{ij}$ & $1$ (none)\\
Radius set & $\mathcal{R}$ & $\{0.02{:}0.02{:}0.20\}$ (10 radii)\\
Aggregation & --- &
$\operatorname{mean}_{r\in\mathcal R}
\lvert\widehat L(r)-r\rvert/r$\\
Numerical floor & $\varepsilon$ & $10^{-12}$\\
\bottomrule
\end{tabular}%
}

\endgroup
\end{table}